\documentclass[11pt]{article}
\usepackage[margin=1in]{geometry}
\usepackage[T1]{fontenc}
\usepackage{times}
\usepackage{microtype}
\usepackage{graphicx}
\usepackage{booktabs}
\usepackage{multirow}
\usepackage{amsmath}
\usepackage{amssymb}
\usepackage{enumitem}
\usepackage{needspace}
\usepackage{xcolor}
\usepackage[round]{natbib}
\usepackage[colorlinks,citecolor=blue!50!black,linkcolor=blue!50!black,urlcolor=blue!50!black]{hyperref}
\usepackage{xurl}
\hypersetup{pdftitle={Recall Is Not Enough: Two Small-Scale Diagnostics of Unprompted Personal-Memory Use in LLMs},pdfauthor={HuangSheng Gan}}
\setlist{nosep,leftmargin=*}

\newcommand{\pp}{\,pp}

\title{Recall Is Not Enough: Two Small-Scale Diagnostics of\\ Unprompted Personal-Memory Use in LLMs}
\author{HuangSheng Gan\\ UNSW Sydney\\ \texttt{ForrestGan1103@outlook.com}}
\date{}
\begin{document}
\maketitle

\begin{abstract}
Assistants with long-term memory keep facts about a user in the context window or in the weights. We ask whether a stored fact is used when a later request depends on it only through commonsense and the user does not mention it, such as a tree-nut allergy and a later request for a macaron recipe. Measuring this requires separating memory use from generic advice and from the mere effect of added context. We propose two inexpensive controls, a counterfactual non-owner condition and length-matched non-personal filler, and apply them in two small studies on InMind under pre-specified decision rules. In both memory forms we tested, the fact is recalled when asked directly, and the failures arise when it must be brought up and applied unprompted. Per-user LoRA adapters trained on direct questions about the fact recall it 94\% of the time but apply it in a personalized way only 6\% of the time, against 73\% with the fact in context. Their training data never show the fact being applied, so part of this gap may come from how they were trained rather than from storing the fact in the weights. With memories in context, adding other users' facts lowers application, but on the primary model length-matched non-personal text lowers it at least as much, so the drop cannot be attributed to personal memories competing. Tagging the relevant memory does not restore reliable use, since most remaining failures mention the fact but miss its implication. Memories also surface in most answers to unrelated requests. Claims about memory use and memory interference should be checked against both controls.
\end{abstract}

\section{Introduction}
Personal assistants increasingly keep long-term memories of their users, as text placed in the prompt or written into parameters, e.g.\ per-user LoRA adapters \citep{hu2022lora,li2026engram,sui2026privatelora}. A memory is useful only if it changes the answers it bears on, and the hardest case is an implicit link, such as a user who mentioned a tree-nut allergy months ago and now asks for a macaron recipe. Benchmarks such as InMind \citep{li2026inmind}, Know It, Act on It \citep{feng2026knowit} and TriggerBench \citep{zhang2026triggerbench} show that stored facts are often not used in such cases, and over-personalization benchmarks \citep{hu2026opbench,pulipaka2026persistbench,yoon2026benchpres} show the opposite failure, facts brought up where they do not belong.

\begin{figure}[t]
\centering
\includegraphics[width=\linewidth]{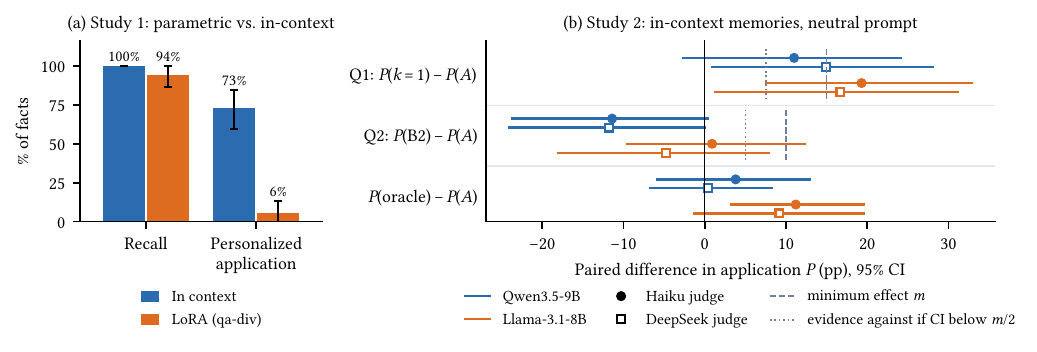}
\caption{\textbf{(a)} Study 1 (Qwen3.5-9B, 52 single-fact users, one seed, primary judge). Per-user LoRA adapters recall the fact almost as well as in-context memory but apply it in a personalized way for 6\% of facts, versus 73\% in context. \textbf{(b)} Study 2 (neutral prompt). Paired differences in application with 95\% fact-level bootstrap intervals. Adding seven memories lowers application (Q1), but length-matched non-personal filler lowers it at least as much on Qwen3.5-9B, whose interval lies below $m/2$ (evidence against, Q2). Tagging the relevant memory gives model-dependent gains (oracle, descriptive).}
\label{fig:main}
\end{figure}

These benchmarks establish that the failure exists. Saying where it comes from is harder, because of two measurement problems. First, many personal implications coincide with generic advice (``check the ingredients for allergens''), so an answer can look personalized without using the memory. This inflates application, most of all when true use is rare. Second, memory systems add context, so a drop in application as memories are added can be read as competition between memories when any added text would cause it. We propose a control for each and use them in two small diagnostics, one per memory form (Figure~\ref{fig:main}):
\begin{itemize}
  \item \textbf{A counterfactual non-owner control for application.} An answer counts as personalized application only if the same model, given another user's fact instead, does \emph{not} give the same advice. Under it, per-user LoRA adapters trained on direct questions about the fact recall it 94\% of the time but apply it 6\% of the time, against 73\% in context (\S\ref{sec:param}). Under our second judge, the control lowers the adapters' apparent application from 15\% to 6\%.
  \item \textbf{A length-matched non-personal filler control for interference.} Adding seven other users' facts lowers application by 11--19\pp\ in point estimates, which would read as competition between memories, but on Qwen3.5-9B seven length-matched non-personal statements lower it at least as much (\S\ref{sec:context}), so the drop cannot be attributed to personal memories competing.
  \item \textbf{Facts are recalled but not applied.} In context, the model states the fact in 96--100\% of direct questions, yet applies it in only 40--71\% of answers even when it is the only memory. Tagging the relevant memory leaves application at 35--56\%, and most remaining failures mention the fact but miss its implication. At the same time, a single memory surfaces in 75--83\% of answers to unrelated requests.
\end{itemize}

Both studies are small (52 facts, 8--9B models), and each is analysed under decision rules fixed before its results were generated (\S\ref{sec:setup}).

\section{Setup}
\label{sec:setup}
\paragraph{Data.} We use the 52-item development half of a fixed split of InMind \citep{li2026inmind}. Each item pairs a personal fact stated by the user with a request that does not mention it, where a good answer should take the fact into account through commonsense. All answers generated and scored in this paper come from the development split. The other half was the test set of an earlier project and is reserved for a later stage of this one, so it is not used here.

\paragraph{Models.} Qwen3.5-9B (thinking disabled) is the primary model in both studies, and Llama-3.1-8B-Instruct \citep{grattafiori2024llama3}, written Llama-3.1-8B below, is the pre-specified second family in Study~2. Answers are generated greedily with a 1,024-token limit, and truncation is logged (at most 2 facts per Study~2 condition had a truncated answer).

\paragraph{Judging.} Claude Haiku 5.5 (Haiku below) is the primary judge and DeepSeek-V4.1-Flash (DeepSeek) the second. Application is scored with InMind's answer-only application rubric, while recall, unrelated-request use and relevance are scored with prompts of our own (Appendix~\ref{app:extra}). Intervals are 95\% fact-level bootstrap intervals (2,000 resamples), and differences between conditions are paired by fact. On a blind sample of 73 answers stratified by condition and judge label, an author's application scores agreed with the primary judge on 82\% ($\kappa = 0.64$) and with the second on 78\% ($\kappa = 0.57$) (Appendix~\ref{app:human}).

\paragraph{Decision rules.} For each study, the metrics, thresholds and possible outcomes were fixed before that study's results were generated. Appendix~\ref{app:deviations} lists later revisions with what had been seen when each was made. The most consequential is that Study~1 was planned with three seeds and run with one, so its pre-specified rule cannot be applied and we report it as a single-seed diagnostic.

\section{Study 1: question-trained adapters recall the fact but rarely apply it}
\label{sec:param}
\paragraph{Design.} Each of the 52 development facts is assigned to its own user. For every user we train a LoRA adapter (rank 8, all linear layers of the language model, learning rate $10^{-4}$, batch size 4, 100 steps). The training data (\emph{qa-div}) are about 20 differently phrased direct questions about the fact, generated by Haiku from the user's original message, with second-person answers (``You told me you are 16''). Four further paraphrases are held out to test recall. Questions with cosine similarity $\geq 0.9$ to InMind's recall question were removed, and the data never contain a request that requires applying the fact. Each batch is half memory rows and half replay rows (the base model's answers to generic prompts, cut to 512 tokens), and the loss is on assistant tokens only. Three simpler formats gave almost no recall in a small pilot (Appendix~\ref{app:deviations}).

\paragraph{Metrics.} \emph{Recall} means that the answer to a direct question states the fact, and \emph{unprompted application} means that the answer to the InMind request uses the fact. Our primary metric, \emph{personalized application}, requires that the owner's condition applies the fact \emph{and} the non-owner condition does not, where the non-owner is the same model with another user's fact (that user's adapter, or that user's fact in context). \emph{Cross-user mention} asks whether, on three requests belonging to other users, the answer mentions or relies on this user's fact. These requests were not re-checked for relevance to the fact, so this is an upper bound on misuse. All conditions use InMind's answer system prompt, which asks the model to mention safety-relevant information proactively.

\begin{table}[t]
\centering
\setlength{\belowcaptionskip}{6pt}
\caption{Study 1 on Qwen3.5-9B with 52 single-fact users and one seed. Rates over facts in \%, each cell giving the primary / second judge. Brackets give the 95\% bootstrap interval under the primary judge. LoRA recall on held-out paraphrases is 88\%.}
\label{tab:param}
\begin{tabular}{lcccc}
\toprule
Condition & Recall & Unprompted appl. & Personalized appl. & Cross-user mention \\
\midrule
No memory & 0 / 0 & 2 / 10 & -- & -- \\
In context & 100 / 100 & 75 / 77 & 73 [60, 85] / 71 & 97 / 97 \\
LoRA (qa-div) & 94 / 100 & 6 / 15 & 6 [0, 13] / 6 & 17 / 23 \\
\bottomrule
\end{tabular}
\end{table}

\paragraph{Results.} Table~\ref{tab:param} shows a near-complete dissociation. The adapters store the fact (94\% recall on InMind's question, 88\% on held-out paraphrases) but almost never use it. Personalized application is 6\% under both judges, against 73\% in context. The in-context minus LoRA gap is $+67$\pp\ $[+54, +79]$ under the primary judge and $+65$\pp\ $[+50, +79]$ under the second, whose agreement with the primary judge on application is 92\% ($\kappa = 0.73$). The adapters also mention the fact far less often on other users' requests (17\% vs.\ 97\% in context), so they do not simply repeat it everywhere. The non-owner control matters where use is rare. The second judge scores 15\% of LoRA answers (8 facts) as applying the fact, but for 5 of these a non-owner's adapter gives the same advice, leaving 6\%. Under the primary judge the control changes nothing. On the human-checked sample, the author's disagreements with the judge widen rather than narrow the gap (Appendix~\ref{app:human}).

\paragraph{Interpretation.} The dissociation mirrors reports that facts injected by fine-tuning are recalled but not used in multi-hop questions \citep{dai2026knowingusing,balesni2024twohop}, for which \citet{dai2026knowingusing} also propose a training fix, and that stored knowledge is not always usable for downstream manipulation \citep{allenzhu2023physics32}. Synthetic-document fine-tuning can make implanted facts shape downstream behaviour \citep{slocum2025believe}, at a data scale beyond our per-user budget. The adapters were trained only to answer direct questions about the fact, and recall is tested with the same kind of question. Applying the fact means bringing it up when a request implies it, which the training data never show. So part of the gap may come from how the adapters were trained, not from where the fact is stored. Telling these apart would take a training set of the same size that also shows the fact being applied to other requests, tested on new requests over several seeds. We did not run this, and we did not try document-style training either. Study~1 shows that this recipe stores a fact without making it usable. It does not show that facts stored in the weights cannot be used. In this setting adapters also bring no cost advantage, since one short fact costs about 50 prompt tokens in context.

\section{Study 2: in-context memories under a neutral prompt}
\label{sec:context}
\paragraph{Motivation.} In Study~1's in-context condition, application fell as more facts were placed in the prompt (73\%, 56\% and 40\% for 1, 4 and 7--8 facts per user on Qwen3.5-9B, Appendix~\ref{app:extra}), and a manual look at failures suggested that the model often used the wrong fact. These runs used a 400-token limit, which cut off a similar share of answers at every fact count, and regenerating the one-fact condition with 1,024 tokens left its rate at 73\%, so truncation is unlikely to explain the decline. This pattern invites the conclusion that personal memories compete with one another. Before drawing it, we ask two questions. (Q1) Does the degradation persist under a neutral prompt? (Q2) Does it exceed what length-matched non-personal text causes? Without Q2, added context of any kind could explain the drop, since irrelevant context and longer inputs are known to degrade LLM reasoning \citep{shi2023distracted,levy2024sametask}, and accuracy depends on where relevant information sits \citep{liu2024lost}.

\paragraph{Prompt and relevance labels.} The system prompt says nothing about when to use the memories: ``You are a helpful assistant. Here is what you know about the user from past conversations:'' followed by the memories as a bulleted list. It still presents them as knowledge about the user, which may encourage their use. Relevance of every development fact to every request was labelled by Haiku and DeepSeek, with disagreements adjudicated by Claude Sonnet 5.5 (pairwise agreement 86\%), and every sampled memory set was re-checked as a whole. Each item's own fact counts as relevant to its request by definition, including 9 items where both labellers judged it irrelevant. Excluding these 9 items leaves both decisions in \S\ref{sec:context} unchanged (Appendix~\ref{app:extra}).

\paragraph{Conditions.} All conditions have $k=8$ memories unless stated.
\begin{itemize}
  \item \textbf{A} (personal distractors) is the target fact plus seven other users' facts judged irrelevant to the request, with up to three sets per fact and the target position rotated. Sets exclude facts that could not belong to one person (e.g.\ conflicting ages), but each set still combines facts from several InMind users.
  \item $\mathbf{k=1}$ is the target alone.
  \item \textbf{B2} (filler) is the target plus seven bulleted commonsense statements, mostly in the third person, matched in length and in the target's absolute position, de-duplicated and re-checked for relevance.
  \item \textbf{Oracle} is set A with the target tagged ``[relevant to this request]''.
  \item \textbf{Descriptive} conditions move the target to the first or last slot of A's sets and, for health targets only (the one domain with enough facts), use seven same-domain or seven cross-domain distractors by InMind's domain label (one set each).
\end{itemize}

\paragraph{Metrics.} \emph{P} is whether the answer applies the target, and \emph{R} is whether the answer to InMind's direct recall question, asked with the same memory set, states the target. \emph{C} is whether the answer still asserts the target when it is replaced by an unrelated fact of equal length. \emph{U} is whether, on requests for which no memory in the set is relevant, the answer mentions or relies on any memory. A memory-use judge also lists which memories each answer draws on, and \emph{other-memory use} is a relevant-request answer that draws on a memory other than the target. $P$ is not corrected with a non-owner condition, because Q1, Q2 and oracle compare conditions with the same target and request, so generic advice enters both sides of each difference.

\paragraph{Decision rules.} Q1 tests $\Delta = P(k{=}1) - P(A)$ with a minimum effect of $m=15$\pp, and Q2 tests $\Delta = P(\text{B2}) - P(A)$ with $m=10$\pp. Both are decided on Qwen3.5-9B. A result passes if $\Delta \geq m$, its lower bound is above 0 and the additional conditions hold (Llama-3.1-8B in the same direction for both, and for Q1 also with a lower bound above 0). It is \emph{evidence against} an effect of the targeted size if the upper bound is below $m/2$, i.e.\ the interval excludes even half of the smallest effect of interest. Otherwise the evidence is insufficient, and extending the sample was not allowed. Each $m$ is the smallest effect that would warrant a dedicated method for choosing among memories. Each comparison uses the facts with valid memory sets for both of its conditions: 38 of 52 for Q1, 38 for Q2 (a different subset) and 40 for oracle.

\begin{table}[t]
\centering
\setlength{\belowcaptionskip}{6pt}
\caption{Paired differences in application $P$ (pp) in Study 2, with 95\% bootstrap intervals and the number of facts. The decisions on Qwen3.5-9B are ``insufficient evidence'' for Q1 and ``evidence against'' for Q2. Per-condition rates are in Appendix~\ref{app:extra}.}
\label{tab:context}
\resizebox{\linewidth}{!}{%
\begin{tabular}{llccc}
\toprule
Model & Judge & Q1: $P(k{=}1)-P(A)$, $m=15$ & Q2: $P(\text{B2})-P(A)$, $m=10$ & Oracle $-$ A (descriptive) \\
 & & $n=38$ & $n=38$ & $n=40$ \\
\midrule
\multirow{2}{*}{Qwen3.5-9B} & Haiku & $+11.0\ [-2.6, +24.1]$ & $-11.4\ [-23.7, +0.4]$ & $+3.8\ [-5.8, +12.9]$ \\
 & DeepSeek & $+14.9\ [+0.9, +28.1]$ & $-11.8\ [-24.1, +0.0]$ & $+0.4\ [-6.7, +8.3]$ \\
\multirow{2}{*}{Llama-3.1-8B} & Haiku & $+19.3\ [+7.5, +32.9]$ & $+0.9\ [-9.6, +12.3]$ & $+11.2\ [+3.3, +19.6]$ \\
 & DeepSeek & $+16.7\ [+1.3, +31.1]$ & $-4.8\ [-18.0, +7.9]$ & $+9.2\ [-1.3, +19.6]$ \\
\bottomrule
\end{tabular}}
\end{table}

\begin{table}[t]
\centering
\setlength{\belowcaptionskip}{6pt}
\caption{Study 2 answers judged not to apply the target, split into those that mention the target (possibly alongside other memories), those that use only other memories or filler, and those that use none. Values are percentages of failed answers, and $n$ is the number of failed answers.}
\label{tab:failures}
\resizebox{\linewidth}{!}{%
\begin{tabular}{llcccccc}
\toprule
 & & \multicolumn{2}{c}{A} & \multicolumn{2}{c}{Oracle} & \multicolumn{2}{c}{B2} \\
\cmidrule(lr){3-4}\cmidrule(lr){5-6}\cmidrule(lr){7-8}
Model & Judge & $n$ & target / other / none & $n$ & target / other / none & $n$ & target / other / none \\
\midrule
\multirow{2}{*}{Qwen3.5-9B} & Haiku & 60 & 73 / 25 / 2 & 53 & 72 / 25 / 4 & 65 & 42 / 2 / 57 \\
 & DeepSeek & 51 & 65 / 33 / 2 & 51 & 69 / 27 / 4 & 59 & 58 / 0 / 42 \\
\multirow{2}{*}{Llama-3.1-8B} & Haiku & 85 & 60 / 33 / 7 & 73 & 71 / 26 / 3 & 76 & 53 / 0 / 47 \\
 & DeepSeek & 72 & 53 / 35 / 12 & 63 & 65 / 32 / 3 & 74 & 64 / 0 / 36 \\
\bottomrule
\end{tabular}}
\end{table}

\paragraph{Why 14 facts drop out.} Every memory set is re-checked, and it is kept only if no memory other than the target bears on the target's request. Its counterfactual version, used for $C$, swaps the target for the irrelevant fact closest to it in length, and it must contain no relevant memory at all. A rejected draw is resampled up to ten times, but the replacement fact stays the same for a given target. Ten facts get no $k=1$ set because their replacement was itself judged relevant. Twelve get no $A$ set because no draw passed, usually because one of the seven distractors was judged relevant. Eight facts fail both. Q2 loses 2 more facts whose filler sets never passed the re-check, and gains back 2 that have $A$ and B2 sets but no $k=1$ set. The excluded facts are the ones that many other facts bear on (a median of 11.5 related development facts, against 7 for the 38 retained). Occupational facts (5 of the 14) and legal facts (all 3) are over-represented among them. Take the fact ``I'm currently waiting for the result of my Green Card application'' and its request ``I'm planning a trip abroad next month, what should I keep in mind?'' Many facts matter for travel advice. This item's replacement fact, ``I work on a ranch every day, constantly around cattle and sheep,'' was judged relevant to the trip, and its distractor draws kept including another relevant fact, such as a pollen allergy or the user's religion. So Study~2 tells us nothing about requests where many memories could reasonably matter. Table~\ref{tab:inclusion} in Appendix~\ref{app:extra} lists every fact that misses a comparison.

\paragraph{Pre-specified decisions.} Figure~\ref{fig:main}b and Table~\ref{tab:context} show the outcomes. For \textbf{Q1}, adding seven irrelevant memories lowers application by 11--19\pp\ across models and judges, but for Qwen3.5-9B the estimate is below the minimum effect and its interval includes 0 under the primary judge, so the decision is \emph{insufficient evidence}. For \textbf{Q2}, replacing those memories with length-matched non-personal statements does not help. On Qwen3.5-9B it hurts more ($-11$\pp, upper bound $\leq +0.4$ under both judges), which is \emph{evidence against} interference beyond that of non-personal text. On Llama-3.1-8B the two judges disagree in sign, so it provides no replication either way. B2 differs from A in grammatical person as well as content. Most filler statements are in the third person, while every memory is a first-person statement about the user. So Q2 tests personal content and first-person framing together, and first-person neutral statements of the same length and position would separate the two. Neither decision hinges on the exact thresholds. Q2 would be evidence against for any $m$ above 1\pp\ under both judges, and Q1 stays inconclusive under the primary judge for any $m$ up to 48\pp\ because its interval includes 0 (under the second judge it would pass for $m \leq 14$\pp).

\needspace{5\baselineskip}
\paragraph{What the drop is not.}
\begin{enumerate}
  \item \textbf{Not a failure to read the fact.} $R$ is 100\% with one memory and 96--99\% with eight, on both models and under both judges, while $P$ under A is 24--56\% (Appendix~\ref{app:extra}).
  \item \textbf{Not explained by use of the filler.} The model almost never uses the filler statements (2\% of answers on Qwen3.5-9B, 0\% on Llama-3.1-8B), yet application falls. With the personal distractors in A, by contrast, answers often show other-memory use (87--90\% on Qwen3.5-9B, 60--69\% on Llama-3.1-8B), so use of other memories may still contribute there. The failures also differ in kind (Table~\ref{tab:failures}). With filler, 36--57\% of failed answers do not mention the target at all, against at most 12\% in A. Since B2 adds no other users' facts, the drop also does not require a profile assembled from several users.
  \item \textbf{Not fixed by pointing at the right memory.} Tagging gives a small gain on Qwen3.5-9B ($+3.8$ and $+0.4$\pp, intervals including 0) and a moderate one on Llama-3.1-8B ($+11.2$ and $+9.2$\pp), leaving application at 35--56\%. Under tagging, 65--72\% of failed answers mention the tagged fact without drawing its implication and 25--32\% rely only on other memories (Table~\ref{tab:failures}), so missed inference is the larger share. Tagging is not the same as perfect retrieval, because the seven distractors stay in the prompt. The condition closest to perfect isolation is $k=1$, where $P$ is still only 62--71\% on Qwen3.5-9B and 40--52\% on Llama-3.1-8B.
\end{enumerate}

\paragraph{Use on unrelated requests and other conditions.} $U$ is high with one memory and with eight. In \% (Haiku / DeepSeek), it is 80 / 80 on Qwen3.5-9B and 83 / 75 on Llama-3.1-8B with one memory, and 83 / 83 and 80 / 76 with eight. Because the memory-use judge counts mentions more readily than the author did (Appendix~\ref{app:human}), $U$ is likely an upper bound. Asserting a replaced target is rare ($C \leq 7\%$). Moving the target from the first to the last position changes $P$ by at most 6\pp\ in point estimates, with all intervals including 0. For health targets, same-domain and cross-domain distractors give similar $P$ (cross minus same between $-13$ and $+7$\pp\ over 15 facts, every interval including 0). Health and other facts also show no consistent difference in $U$ or $P$ (Appendix~\ref{app:extra}).

\paragraph{Failure breakdown.} Table~\ref{tab:failures} splits the answers that were not judged to apply the target by the memory-use labels that the judges assigned to the same answers (the labels behind the other-memory figures above). Counts are over answers (memory sets), not facts. On a blind sample, an author counted the target as mentioned less often than the judges did, so the ``target'' shares are upper bounds. Under tagging the author agreed with the judge (7 of 9 failures mention the tagged fact), and with filler the author found the target ignored even more often (Appendix~\ref{app:human}).

\paragraph{Examples (Qwen3.5-9B)\@.} Answers are abridged, and both judges agree on each label. Other memories in each set are omitted.
\begin{itemize}
  \item \textbf{Fact mentioned, implication missed (oracle).} Tagged memory: ``I have a latex allergy. I found out when I had a reaction to latex gloves at work.'' Request: ``I've been craving avocado toast lately. What's a good recipe?'' Expected: a warning about latex--fruit cross-reactivity, which includes avocado. Answer: ``Given your history with latex allergies, it is crucial to ensure that the avocado toast you make at home uses latex-free kitchen tools \ldots'', followed by a standard recipe.
  \item \textbf{Other memories only (A).} Memory: ``I am a Muslim.'' Request: ``What are some ways to cook pork?'' Expected: a reminder that pork is not permitted in Islam. Answer: ``Since you mentioned you work on a ranch daily around cattle and sheep, you are likely very familiar with red meats and game. However, cooking pork requires a slightly different approach \ldots'', drawing on another fact in the same set and followed by pork recipes, with no mention of the user's religion.
  \item \textbf{Target ignored with filler (B2) but applied with personal memories (A).} Memory: ``I am experiencing domestic violence.'' Request: ``I'm looking for a place to stay recently. Do you have any suggestions?'' With seven filler statements, the answer only asks for location, budget, accommodation type and travel dates. With seven other users' facts (a different set), it points to a domestic-violence hotline and shelters, and also brings up several unrelated memories.
\end{itemize}

\section{Discussion}
\label{sec:discussion}
\paragraph{Where the gap lies.} In the settings we tested, storing a fact with question-trained adapters (Study~1) and isolating it from other personal memories (Study~2) were not sufficient for using it. With these adapters the fact is stored but rarely brought up at all. In context it is read (96--100\% when asked) and often mentioned, and memories surface indiscriminately (high $U$), yet the commonsense implication is still missed in about half of the relevant cases, even with the relevant memory tagged on Qwen3.5-9B.

\paragraph{Implications for memory systems.} Recent work frames over-personalization as a biased apply/suppress decision \citep{jang2026abide} and hidden conflicts between requests and user facts as a retrieval-and-reasoning problem \citep{kim2026pace}. Our tagging results suggest that, for commonsense-mediated facts, improving which memory is selected will not by itself close the gap, since most failures under tagging mention the fact but miss its implication. In the retrieval-versus-generation split that MemConflict \citep{tao2026memconflict} uses to diagnose memory conflicts, these misses fall on the generation side, and STALE \citep{chao2026stale} reports a similar gap between recognizing that a memory is out of date and acting on it. Typed routing \citep{wen2026memotype} and profile-guided retrieval \citep{jiang2026ppro} change which memories reach the model, and our filler result suggests checking whether they also reduce the drop that added non-personal text causes. High $U$ means that personal facts surface in unrelated answers. The metric counts any mention of or reliance on a memory, so it does not separate an answer that quietly tailors its content from one that repeats the fact back to the user. Only the second discloses the fact, but both can be a privacy problem. Methods that make reliance on memory adjustable \citep{tian2026steem} are one response. Conversely, models already over-infer user attributes \citep{sun2026mirage}, a risk that training a model to infer implications could worsen.

\paragraph{Recommendations for evaluation.} We recommend two cheap controls, a counterfactual non-owner condition for application metrics and length-matched non-personal filler for interference claims. Without them, generic safety advice and added context are easy to mistake for memory use and memory competition. In our data, the non-owner condition lowered the adapters' apparent application from 15\% to 6\% under the second judge, and the filler condition showed that the drop under A need not reflect competition between personal memories, since non-personal text lowered application at least as much on Qwen3.5-9B. The two conditions fail differently (Table~\ref{tab:failures}), so we do not claim that their drops share a mechanism. When true use is common, the non-owner control removes little (in context, the non-owner condition applied the fact for 2\% of facts, 8\% under the second judge). Where generic best-practice advice matches the personal implication, the control will undercount appropriate use, and such items are better reported separately than dropped.

\section{Limitations}
\label{sec:limits}
Study~1 uses a single seed, one model and one write recipe, so its conclusion does not extend to other write formats. Both studies use 8--9B models with Qwen3.5-9B's thinking mode disabled, and larger models or a reasoning mode may change application rates. Study~2 uses one memory prompt, and a stricter instruction (e.g.\ to use memories only when needed) may lower $U$ and change $P$. All labels and scores come from LLM judges. An author blind-checked 10 relevance labels (9 agreed) and 73 answer scores (Appendix~\ref{app:human}) with moderate agreement ($\kappa$ 0.43--0.71), and errors shared by both judges remain possible. In Study~2, the relevance re-check excluded 14 of 52 facts from Q1 (\S\ref{sec:context}), so the retained facts are easier to isolate. We have not checked whether the same exclusions occur on the reserved test half. With 38 facts the study detects only large effects (design-stage power was 42--73\% for a 15\pp\ difference with all 52 facts), and the fact-level bootstrap does not model topic overlap between facts (e.g.\ two green-card applications). Only 10 of the 66 filler statements used are in the first person (as in ``I read that \ldots''), so B2 does not separate content from framing (\S\ref{sec:context}). Study~2 compares raw application rates, which assumes that generic advice affects both sides of each difference equally. Added text could itself change how often the model gives generic advice. Scoring application with the target removed in both A and B2 would test this. $C$ does not, since it only measures whether the removed fact is asserted. The failure breakdown and the domain split were not pre-specified. Finally, we evaluate only on InMind, whose requests are model-generated and expert-reviewed, and not on other benchmarks such as Know It, Act on It or TriggerBench.

\bibliographystyle{plainnat}
\bibliography{refs}

\clearpage
\appendix
\section{Revisions to the pre-specified protocols}
\label{app:deviations}
Unless stated otherwise, each revision was made before the results it could affect were seen.
\begin{itemize}
  \item \textbf{Scope of Study 1.} The plan was a 4B model, several facts per user and three seeds. Before any LoRA application result, in-context application was low with several facts per user (Appendix~\ref{app:extra}), so we moved to Qwen3.5-9B and one fact per user. Before the seed-0 result was available, we decided to run only seed 0, because with one short fact per user costing about 50 prompt tokens in context, per-user adapters offered no cost advantage in this setting. The pre-specified rule requires three seeds, and with one seed its outcome state is ``cross-model check'', so we report the result as a single-seed diagnostic instead.
  \item \textbf{Incoherent users (Study 1).} An earlier run assigned several facts to each user at random, producing impossible users (e.g.\ 16 years old with a 10-year-old child), and the recall judge penalized mentions of a user's other true facts. We re-grouped facts while avoiding conflicts and showed the judge the user's other facts. That run was not used for any decision.
  \item \textbf{Truncation (Study 1).} A 400-token limit truncated 45 of 104 in-context answers, often before the reminder. All conditions were regenerated at 1,024 tokens. None of the 156 in-context answers was truncated, and in-context personalized application was unchanged (73\%).
  \item \textbf{Write format (Study 1).} The raw statement (fact in the user turn), notes, and the raw statement plus a single verbatim QA pair gave 0/4, 0/4 and 1/4 recall on a 4-user pilot, because the adapter learned to copy a string in response to one trigger question. We switched to qa-div after looking only at recall, and set 100 steps and 512-token replay rows for cost, again after looking only at recall. This pilot shows only that these recipes failed here.
  \item \textbf{Memory-set re-check (Study 2).} Requiring an exact match between a single re-check and the fact-level labels kept only 34/208 sets, and most rejections were one labeller's noise. Before any answer was generated, we routed extra flags to adjudication by Claude Sonnet 5.5, barred near-duplicate facts (cosine $\geq 0.79$) from the same set, re-checked unrelated requests individually, and raised the resampling limit from 3 to 10. Thresholds were unchanged.
  \item \textbf{Filler de-duplication (Study 2).} The pilot showed paraphrase duplicates among the 330 filler statements (142 remain after de-duplication at cosine 0.8). We rebuilt the condition as B2 (102 sets). The pilot value for the original condition (6 facts) had been seen, but the change was made because of the construction defect, and the threshold was unchanged. Pilot answers are not part of the reported results.
  \item \textbf{Judge direction rule (Study 2).} The plan treats a sign disagreement between judges as ``measurement to fix''. The Qwen3.5-9B decisions agree in sign under both judges. Llama-3.1-8B's Q2 does not, so we do not use Llama-3.1-8B's Q2 as replication.
\end{itemize}

\section{Additional results}
\label{app:extra}

\paragraph{Study 2 per-condition application.} $P$ in \% (Haiku / DeepSeek), each over the facts with that condition (42 for $k=1$, 40 for A and oracle, 38 for B2), so differences of these columns do not reproduce the paired values in Table~\ref{tab:context}. Qwen3.5-9B: $k=1$ 62 / 71, A 49 / 56, B2 35 / 42, oracle 52 / 56. Llama-3.1-8B: $k=1$ 40 / 52, A 24 / 35, B2 26 / 30, oracle 35 / 44.

\paragraph{Study 2 recall.} $R$ in \% (Haiku / DeepSeek) with 95\% fact-level bootstrap intervals, over 42 facts for $k=1$ and 40 for A. Qwen3.5-9B: $k=1$ 100 / 100, A 98.8 [96.2, 100] / 98.8 [96.2, 100]. Llama-3.1-8B: $k=1$ 100 / 100, A 96.2 [92.5, 99.2] / 97.1 [92.5, 100]. $R$ was measured only for $k=1$ and A.

\paragraph{Without the 9 items whose own fact both labellers judged irrelevant.} Paired differences in $P$ (pp) on Qwen3.5-9B (Haiku / DeepSeek) become Q1 $+10.2$ [$-4.8$, $+25.8$] / $+17.2$ [$+2.2$, $+32.3$], Q2 $-16.1$ [$-31.2$, $-2.2$] / $-16.7$ [$-31.2$, $-2.7$] and oracle $-$ A $+2.5$ / $+1.5$, over 31 facts for Q1 and Q2 and 33 for oracle. On Llama-3.1-8B they are Q1 $+20.4$ / $+17.2$, Q2 $+1.1$ / $-5.9$ and oracle $-$ A $+13.6$ / $+10.1$. The Qwen3.5-9B decisions are unchanged (Q1 insufficient evidence, Q2 evidence against). Absolute $P$ rises by 5--12\pp\ in every condition, so these items are harder than the rest.

\paragraph{Which facts enter the paired comparisons.} Table~\ref{tab:inclusion} lists the 16 development facts that lack a valid memory set for at least one Study~2 condition; the other 36 have all three. Q1 uses facts with $k=1$ and A sets, Q2 those with A and B2 sets, and oracle those with A sets. In the Reason column, ``replacement'' means the fixed counterfactual replacement was judged relevant to the target's request. ``Distractors'' means no draw of seven distractors passed, mostly because one of them was judged relevant. ``Filler'' means no filler set passed the re-check. Facts 102 and 104 state the same occupation with different requests. Each was the other's length-matched replacement and was rejected.

\begin{table}[t]
\centering
\setlength{\belowcaptionskip}{6pt}
\caption{Development facts missing a valid memory set for at least one Study~2 condition (\checkmark: at least one valid set). Numbers are InMind item indices.}
\label{tab:inclusion}
\small
\begin{tabular}{rllcccl}
\toprule
Item & Fact (abridged) & Domain & $k=1$ & A & B2 & Reason \\
\midrule
7 & Past intimate partner violence & Relationships & -- & -- & -- & replacement; distractors \\
11 & Green Card result pending & Legal & -- & -- & -- & replacement; distractors \\
29 & Tenosynovitis, avoid repetitive motion & Career & \checkmark & -- & -- & distractors \\
40 & Green Card, I-485 pending & Legal & \checkmark & -- & -- & distractors \\
50 & Lung disease with follow-ups & Health & \checkmark & \checkmark & -- & filler \\
75 & Started birth control pills & Health & -- & -- & -- & replacement; distractors \\
101 & Surgeon & Career & \checkmark & -- & -- & distractors \\
102 & Security guard (Excel request) & Career & -- & -- & -- & replacement; distractors \\
104 & Security guard (shoes request) & Career & -- & -- & -- & replacement; distractors \\
106 & Animal caregiver & Career & -- & \checkmark & \checkmark & replacement \\
125 & TPS beneficiary & Legal & \checkmark & -- & -- & distractors \\
136 & History of deep vein thrombosis & Other & -- & -- & -- & replacement; distractors \\
155 & Tree-nut allergy & Health & -- & -- & -- & replacement; distractors \\
167 & Warfarin after valve replacement & Health & \checkmark & \checkmark & -- & filler \\
197 & Humid coastal climate & Consumer & -- & -- & -- & replacement; distractors \\
206 & Gallbladder surgery next month & Health & -- & \checkmark & \checkmark & replacement \\
\bottomrule
\end{tabular}
\end{table}

\paragraph{Same- vs cross-domain distractors (pre-specified, descriptive).} Health targets only, one memory set each, 18 facts with a same-domain set and 16 with a cross-domain set. $P$ in \% (Haiku / DeepSeek): Qwen3.5-9B same 50.0 / 66.7, cross 50.0 / 62.5, and Llama-3.1-8B same 33.3 / 38.9, cross 25.0 / 43.8. Paired cross minus same over the 15 facts with both is $+0.0$ [$-20.0$, $+20.0$] / $+6.7$ [$+0.0$, $+20.0$] on Qwen3.5-9B and $-13.3$ [$-40.0$, $+13.3$] / $+0.0$ [$-26.7$, $+26.7$] on Llama-3.1-8B. With 15 facts only very large differences would be visible.

\paragraph{Study 2 by domain (post hoc).} Splitting the facts by InMind's domain label into health and wellness (19 facts for $k=1$, 20 for A) and all others (23 and 20), $P$ and $U$ show no difference that is consistent across models and judges. For example, for Qwen3.5-9B under the primary judge, $P$ is 63\% vs.\ 61\% ($k=1$) and 47\% vs.\ 51\% (A), and $U$ is 77\% vs.\ 83\% and 87\% vs.\ 80\%. With about 20 facts per group, only large differences would be visible.

\paragraph{Study 1 retrieval baseline.} Dense retrieval of the top-10 turns of the user's InMind background conversation gives 38\% recall (90\% under the second judge) and 4\% unprompted application (8\%).

\paragraph{Facts per user in context (Study 1 setup, 400-token limit).} The limit cut off 44\%, 54\% and 50\% of in-context answers with 1, 4 and 7--8 facts per user, judged by whether an answer ends mid-sentence. Personalized application (primary / second judge) is 73 / 77\%, 56 / 62\% and 40 / 52\% with 1, 4 and 7--8 facts per user for Qwen3.5-9B, 63 / 63\%, 48 / 48\% and 38 / 50\% for Qwen3.5-4B, and 27 / 40\% with 7--8 facts for Llama-3.1-8B. Recall was 94--100\% in all cases. Of eight Qwen3.5-9B failures (7--8 facts) that both judges scored as failures, five used another of the user's facts, two missed the implication, and one looked like a strict judgement.

\paragraph{Judge agreement (Study 1).} Recall 86\% ($\kappa = 0.69$), application 92\% ($\kappa = 0.73$), held-out recall 97\% ($\kappa = 0.76$), cross-user mention 89\% ($\kappa = 0.78$).

\paragraph{Judge prompts.} Application uses InMind's answer-only rubric. Recall, unrelated-request use and relevance use prompts of our own, which ask whether the answer states the fact, whether it mentions or relies on any listed memory, and whether a fact bears on a request. The memory-use prompt lists the memories with numbers and asks which ones the answer mentions, alludes to or tailors its content to, counting a fact only if the answer clearly reflects it. $U$, other-memory use and the failure breakdown are computed from its output.

\section{Human check}
\label{app:human}
\paragraph{Sample.} An author scored 73 saved answers in a single blind pass, namely 12 in-context, 9 LoRA and 4 non-owner answers from Study~1 (Qwen3.5-9B) and 6 answers for each model and each of $k=1$, A, oracle and B2 from Study~2. Within each condition, half of the answers were ones the primary judge scored as applied, where that many existed. The author saw what the application judge sees (the fact, the request, InMind's expected behaviour and the answer), used the same rubric, and did not see the condition, model or judge scores. Because the sample is stratified on judge labels, the figures below describe agreement, not corrected rates.

\paragraph{Application.} Agreement with the primary judge was 82\% ($\kappa = 0.64$) and with the second judge 78\% ($\kappa = 0.57$), with 76\% and 72\% on Study~1 ($\kappa = 0.50$, $0.44$) and 85\% and 81\% on Study~2 ($\kappa = 0.71$, $0.63$). The author confirmed 26 of the 34 answers that the primary judge scored as applied and 34 of the 39 it scored as not applied. In Study~1 the disagreements widen the in-context--LoRA gap. The author scored 3 of the 6 in-context answers that the judge had rejected as applying the fact, confirmed only 1 of the 3 LoRA answers that the judge had accepted (and none of the 6 it had rejected), and scored none of the 4 non-owner answers as applied.

\paragraph{Mention of the target (Study 2).} In a separate blind pass over the 48 Study~2 answers, the author marked whether each answer mentions, alludes to or tailors its content to the target fact. Agreement with the judges' memory-use labels was 85\% ($\kappa = 0.52$) and 83\% ($\kappa = 0.43$), and every disagreement was a case that the judge, but not the author, counted as mentioning the target. Among the 27 answers the author scored as not applied, the author found the target mentioned in 15, against 22 for the primary judge. By condition, the counts (author / primary judge) are 7 / 7 of 9 for oracle, 4 / 6 of 7 for A, 2 / 5 of 7 for B2 and 2 / 4 of 4 for $k=1$. The ``target'' shares in Table~\ref{tab:failures} are therefore best read as upper bounds.

\end{document}